\RequirePackage{fix-cm}
\documentclass[twocolumn]{svjour3}
\smartqed
\usepackage{graphicx}
\usepackage{amsmath,amsfonts}
\usepackage{booktabs}
\usepackage{array}
\usepackage{xcolor}
\usepackage{url}
\usepackage[hidelinks]{hyperref}
\urldef\ffhqPhotoSource\url{https://www.flickr.com/photos/cfccreates/8577115747/}
\urldef\ffhqPhotoLicense\url{https://creativecommons.org/licenses/by/2.0/}
\newcolumntype{L}{>{\raggedright\arraybackslash\hangindent=1em}p{0.68\linewidth}}
\journalname{Optical Review}
\begin{document}
\raggedbottom
\tolerance=1200 \emergencystretch=1.2em
\setlength{\textfloatsep}{14pt plus 2pt minus 4pt}
\setlength{\dbltextfloatsep}{14pt plus 2pt minus 4pt}

\title{Lensless Live: Real-Time Imaging with an Off-the-Shelf Camera}

\titlerunning{Lensless Live}

\author{Hodaka Kawachi \and
        Jose Reinaldo Cunha Santos A.~V.~Silva Neto \and
        Tomoya Nakamura
}

\authorrunning{H. Kawachi et al.}

\institute{H. Kawachi \at
              SANKEN, The University of Osaka, 8-1 Mihogaoka, Ibaraki, Osaka 567-0047, Japan \\
              \email{kawachi@im.sanken.osaka-u.ac.jp}
           \and
           J. R. C. S. A. V. Silva Neto \at
              D3 Center, The University of Osaka, 2-8 Yamadaoka, Suita, Osaka 565-0871, Japan \\
              \email{vieira@is.ids.osaka-u.ac.jp}
           \and
           T. Nakamura \at
           Graduate School of Engineering Science, The University of Osaka, 1-3 Machikaneyama, Toyonaka, Osaka 560-8531, Japan\\
           School of Computing, Institute of Science Tokyo, 4259 Nagatsuta, Yokohama, Kanagawa 226-8503, Japan\\
           \email{t.nakamura.opt@osaka-u.ac.jp}
}

\date{Received: date / Accepted: date}

\maketitle
\suppressfloats[t]
\begin{figure}[t]
  \centering
  \includegraphics[width=\linewidth]{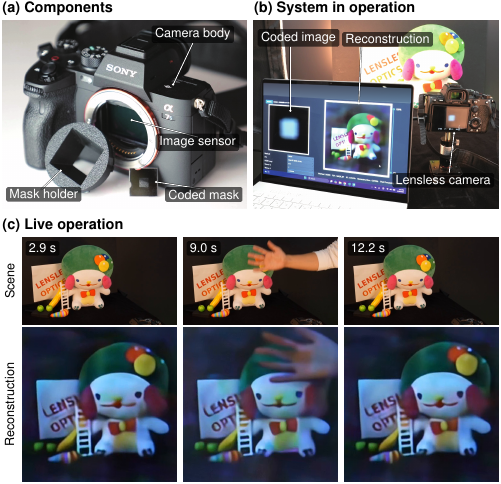}
  \caption{Lensless Live. (a) Components. (b) System in operation. (c) Live operation: the scene (top) and the reconstruction on the screen in the same video frame (bottom) at three times (Online Resource 1). A hand moved in front of the objects appears in the reconstruction.}
  \label{fig:overview}
\end{figure}

\begin{abstract}
Mask-based lensless cameras replace the imaging lens with a thin coded mask and reconstruct the scene computationally. Many prototypes are built on bare image sensors and evaluated on recorded data, and the configuration and performance of a lensless camera that operates live have rarely been documented. Here, we report a live lensless imaging system built on an off-the-shelf interchangeable-lens camera. A coded amplitude mask is attached to the lens mount in place of the lens, and the camera body and sensor are used without modification. Each frame is reconstructed by Wiener filtering with a calibrated point spread function (PSF) and refined in a single forward pass by a pretrained null-space diffusion distillation (NSDD) model. With a Sony $\alpha$7S~III, the system produced 1.8 new reconstructions per second; Wiener filtering and NSDD inference together took only 73~ms per frame, and the longest stage was the capture and transfer of a still image. The finest resolved stripe period was approximately 61~arcmin per line pair, and a horizontal field of view of $40^\circ$ was verified in the Wiener reconstruction. The NSDD model, although trained with a different sensor and mask, could be used for physical objects without retraining once the PSF was calibrated for our system.
\end{abstract}

\section{Introduction}
\label{sec:intro}

Computational lensless imaging realizes imaging without a lens by combining optical encoding with image reconstruction~\cite{Boominathan2022Optica}.
In a mask-based lensless camera, a coded mask placed in front of an image sensor encodes the scene into a coded image, from which the image of the scene is computationally reconstructed.
Because the lens is eliminated, the optical system can be made thin and light.
Since FlatCam and DiffuserCam established computational lensless imaging~\cite{Asif2017FlatCam,Antipa2018DiffuserCam}, a variety of coded masks and reconstruction algorithms have been studied: learning-based reconstruction has substantially improved the image quality~\cite{Monakhova2019Learned,Khan2022FlatNet,SilvaNeto2025SelfSupervised}, and a lensless camera with a Fresnel zone aperture has realized video capture and post-capture refocusing~\cite{Shimano2018FresnelLensless} with later improvements in its resolution~\cite{Nakamura2020FZAColorSynthesis,Zhang2025ProgrammableFZA}.

Many of these studies evaluate image reconstruction on recorded data, with prototypes built on bare image sensors.
Operating a lensless camera live, by contrast, requires that acquisition, reconstruction, and display run continuously, and its update rate, latency, field of view, and resolution depend on the whole chain from the optics to the display.
Live lensless cameras have been shown at conferences and exhibitions, including our own demonstration~\cite{Kawachi2024LenslessDemo}; however, few reports have described how such a camera is configured and how it actually performs.
Whereas LenslessPiCam~\cite{Bezzam2023LenslessPiCam} provides an open platform based on a Raspberry Pi camera, a consumer camera body offers a large image sensor, electronics, and a capture interface that are readily available.

In this paper, we report \emph{Lensless Live}, a live lensless imaging system built on an off-the-shelf interchangeable-lens camera, as shown in Fig.~\ref{fig:overview}.
The idea is to use the lens mount, a standardized mechanical interface, to hold a coded mask instead of a lens.
The camera body, the image sensor, and its cover glass are used without modification; a lens-based camera is thus turned into a lensless camera only by replacing the lens with a mask holder.
We implemented the system on a Sony $\alpha$7S~III.
The coded image is transferred to a laptop computer, reconstructed on a graphics processing unit (GPU), and displayed.
As shown in Fig.~\ref{fig:overview}(c) and Online Resource 1, when a hand is moved in front of the objects, it appears in the displayed reconstruction after a short delay.
The lens-mount approach was first shown at ICASSP~2024 with a radial coded mask~\cite{Kawachi2024LenslessDemo}; this paper documents the current implementation with a binary random amplitude mask, with which all the reported results were obtained.

Each frame is first deconvolved by Wiener filtering using the point spread function (PSF) calibrated for the camera–mask pair. The resulting image is then refined by null-space diffusion distillation (NSDD)~\cite{SilvaNeto2026NSDD}, which distills an iterative diffusion-based solver into a single forward pass of a neural network.
The pretrained NSDD model that we use was trained on lensless measurements of face images captured with a different sensor and a different mask.
For the physical scenes that we tested, it nevertheless worked with its original weights once the PSF of our system was calibrated for the Wiener stage.
Although obtained for a single combination of a camera and a mask, this result suggests that a pretrained model can be carried over to different hardware by calibrating the PSF.

The contributions of this paper are as follows:
\begin{itemize}
  \item the configuration of a lensless camera that uses the lens mount of an unmodified consumer camera, with its PSF calibration and a pipeline for live reconstruction;
  \item the measured performance of the implemented system, namely the update rate with a breakdown of the processing time, the angular resolution, and the horizontal field of view;
  \item the observation that a pretrained NSDD model can be reused in our system without retraining, although its training data were captured with a different sensor and mask.
\end{itemize}

\section{Principle and system design}
\label{sec:principle}

\subsection{Imaging model}
\label{sec:model}

\begin{figure}[!t]
  \centering
  \includegraphics[width=\linewidth]{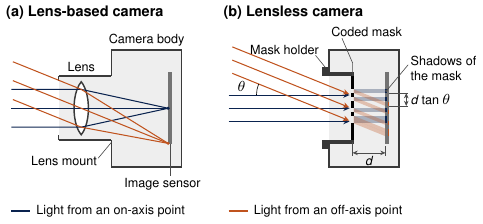}
  \caption{(a) Lens-based camera. (b) Lensless camera, in which a holder attached to the lens mount places a coded mask at a distance $d$ in front of the sensor. The shadow of the mask shifts according to the direction of the point in the scene.}
  \label{fig:principle}
\end{figure}

Figure~\ref{fig:principle} compares a lens-based camera with the lensless camera considered in this paper.
In the lensless camera, a holder attached to the lens mount places a coded amplitude mask in front of the sensor, and no imaging optics are used.
Each point in the scene casts a shadow of the mask pattern on the sensor, and the sensor captures the superposition of these shadows, which we call the coded image.

For incoherent light, image formation is linear with respect to intensity~\cite{Goodman1996FourierOptics}; the shadow cast by a point source is therefore the PSF of the system.
For a point source at an angle $\theta$ from the optical axis, the shadow is displaced by approximately $d\tan\theta$ with almost no change in its shape, where $d$ is the distance between the mask and the sensor (the equivalent distance in air, with refraction in the cover glass neglected).
For a planar scene at a distance $z$ from the mask, the imaging process of each color channel $c\in\{\mathrm{R},\mathrm{G},\mathrm{B}\}$ is thus modeled by a two-dimensional (2D) convolution:
\begin{equation}
  y_c = \mathcal{C}\left[h_c \ast x_c\right] + n_c,
  \label{eq:forward}
\end{equation}
where $y_c$ is the coded image, $x_c$ is the scene geometrically scaled onto the sensor plane, $h_c$ is the PSF, $\ast$ denotes the 2D convolution, $\mathcal{C}[\cdot]$ represents cropping by the finite area of the sensor, and $n_c$ is noise.
In vector form, Eq.~(\ref{eq:forward}) is written as $y=Ax+n$.

This model has three consequences for the design.
First, the PSF is blurred by diffraction and depends on the spectral response of each color channel; we therefore measure it for each combination of a camera and a mask (Sect.~\ref{sec:calibration}).
Second, the shadow is magnified by a factor of $1+d/z$; hence, a calibrated PSF is valid for scenes around the calibration distance.
Third, the angular resolution is governed by the size of the mask cells relative to $d$ and by the diffraction blur, and the field of view is bounded by the angles at which the shadow leaves the sensor area used for reconstruction or the light is vignetted by the mask holder.

\subsection{Image reconstruction}
\label{sec:reconstruction}

To keep the reconstruction time well below the acquisition interval, we combine two non-iterative steps.
The first step is Wiener filtering of each color channel:
\begin{equation}
  x^{\mathrm{W}}_c = \mathcal{F}^{-1}\!\left[\frac{H_c^{*}\,Y_c}{|H_c|^{2} + \lambda}\right],
  \label{eq:wiener}
\end{equation}
where $Y_c$ and $H_c$ are the Fourier transforms of $y_c$ and $h_c$, respectively, the asterisk denotes the complex conjugate, $\mathcal{F}^{-1}$ is the inverse Fourier transform, and $\lambda$ is a regularization parameter.
The coded image and the PSF are zero-padded before the Fourier transform to reduce wrap-around artifacts.
Equation~(\ref{eq:wiener}) inverts the convolution model only approximately: the part of the scene whose shadow falls outside the sensor remains unknown, and the result contains residual noise and artifacts.

The second step compensates for these shortcomings with a learned image prior.
NSDD~\cite{SilvaNeto2026NSDD} builds on the denoising diffusion null-space model (DDNM)~\cite{Wang2023DDNM}, in which the image $\hat{x}_0$ estimated by a pretrained diffusion model at each sampling step is corrected as
\begin{equation}
  \hat{x}'_0 = A^{\dagger}y + (I-A^{\dagger}A)\,\hat{x}_0,
\end{equation}
where $A^{\dagger}$ is the pseudoinverse of $A$.
The first term is the range-space component, which is determined by the measurement, and the second term is the null-space component, which is supplied by the diffusion model.
As in Refs.~\cite{SilvaNeto2026NSDD,Cai2024PhoCoLens}, $A^{\dagger}y$ is approximated by Wiener deconvolution, that is, by $x^{\mathrm{W}}$ in Eq.~(\ref{eq:wiener}).
NSDD distills this iterative solver into a network that outputs, in a single forward pass, a residual to be added to the Wiener reconstruction in place of the second term.
We use the variant examined in the ablation study of Ref.~\cite{SilvaNeto2026NSDD} that receives only the Wiener reconstruction.
The PSF then enters the reconstruction only through the Wiener stage, and the network does not see the coded image, whose appearance strongly depends on the mask pattern.
We therefore expected that the network could be reused for a different camera and mask by calibrating only the PSF.
This reuse is not guaranteed, because the frequencies recovered by Wiener filtering and the artifacts in its output also depend on the sensor and the mask; Sect.~\ref{sec:results} examines this point.

\subsection{Pipeline for live operation}
\label{sec:pipeline-design}

\begin{figure*}[!t]
  \centering
  \includegraphics[width=148mm]{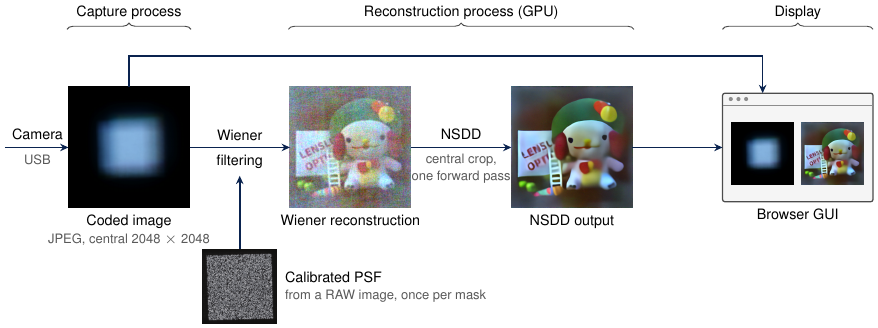}
  \caption{Pipeline for live operation. The capture and reconstruction processes run asynchronously and exchange images through shared memory. The PSF is calibrated once for each mask.}
  \label{fig:pipeline}
\end{figure*}

Figure~\ref{fig:pipeline} shows the pipeline for live operation, in which capture, reconstruction, and display run as separate processes.
The capture process repeatedly acquires a coded image and writes it to shared memory; the reconstruction process waits for a new measurement, reconstructs it, and writes the result to shared memory; and the display periodically requests the latest measurement and the latest reconstruction.
Because the processes are decoupled, each of them works on the latest available image, and the time spent in each stage can be measured separately.

\section{Implementation}
\label{sec:implementation}

\subsection{Camera and coded mask}
\label{sec:hardware}

We implemented the system on a Sony $\alpha$7S~III (ILCE-7SM3), a full-frame mirrorless interchangeable-lens camera with a 12.1-megapixel image sensor (35.6~mm $\times$ 23.8~mm; pixel pitch of approximately 8.4~$\mu$m).
The mask spreads the light from each point in the scene over many pixels, so that the scene is encoded as small differences among the pixel values, and the deconvolution amplifies sensor noise.
We therefore chose a camera with high sensitivity and low noise, which records these small differences accurately.
The software development kit (SDK) of the manufacturer (Sony Camera Remote SDK) allows us to trigger captures and to receive images over USB without modifying the camera.
The same approach applies to other interchangeable-lens cameras, provided that a mask holder fits the lens mount, the shutter can be released without a lens, and the images can be transferred to a computer.

The coded mask is a binary random amplitude mask with $128\times128$ square cells of 50.22~$\mu$m and a nominal open ratio of 50\%.
The pattern of 6.43~mm $\times$ 6.43~mm is located at the center of a 20~mm $\times$ 20~mm glass substrate, which is fixed in a holder that fits the E-mount of the camera, as shown in Fig.~\ref{fig:overview}(a).
The gap between the mask plane and the outer surface of the cover glass of the sensor is 1.5~mm.
This gap is not the distance $d$ in Fig.~\ref{fig:principle}, because it excludes the path from that surface to the photosensitive surface; the reconstruction relies on the measured PSF instead of a nominal value of $d$.

\subsection{PSF calibration}
\label{sec:calibration}

\begin{figure}[!t]
  \centering
  \includegraphics[width=\linewidth]{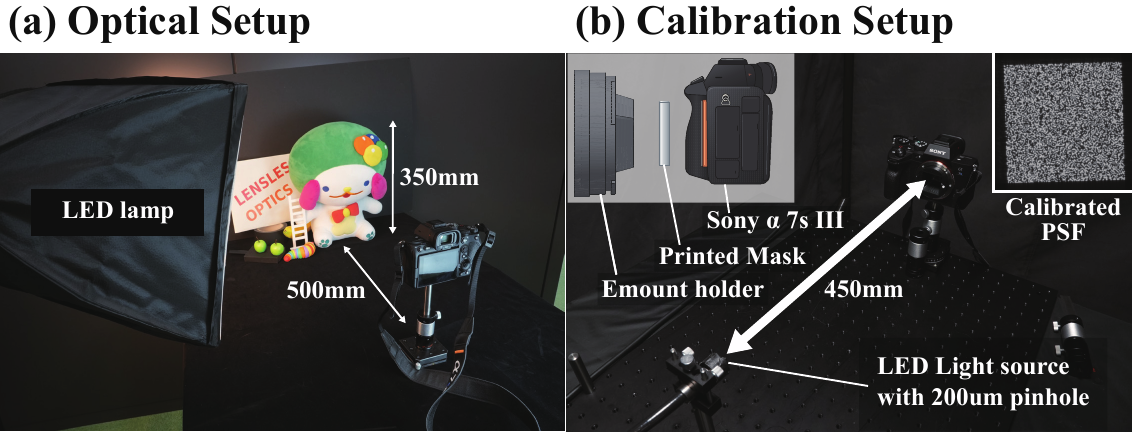}
  \caption{Experimental setups. (a) Imaging of physical objects illuminated by an LED lamp. (b) PSF calibration with a point source formed by an LED and a 200~$\mu$m pinhole. The insets show the mask with its holder and the measured PSF.}
  \label{fig:optical-setup}
\end{figure}

The PSF is measured for each mask with the setup shown in Fig.~\ref{fig:optical-setup}(b).
A point source formed by a light-emitting diode (LED) and a pinhole with a diameter of 200~$\mu$m is placed 450~mm in front of the camera, which is close to the object distances used in the experiments.
The pinhole subtends approximately 1.5~arcmin, which is sufficiently small compared with the angular resolution of the system (Sect.~\ref{sec:resolution}).
An exposure bracket of RAW images is captured, and the longest exposure without saturation is selected, demosaiced linearly, cropped to the central $2048\times2048$ pixels, and normalized to unit sum for each color channel (Appendix~\ref{app:psf}).
The inset of Fig.~\ref{fig:optical-setup}(b) shows the green channel of the PSF obtained in this manner.

\subsection{Software}
\label{sec:software}

The pipeline in Fig.~\ref{fig:pipeline} runs on a laptop computer (Windows~11, Intel Core Ultra 9 386H, NVIDIA GeForce RTX 5080 Laptop GPU).

\paragraph{Capture}
A bridge program written in C++ with the SDK triggers a still capture upon request, and the camera transfers the JPEG image to the computer over USB.
A backend written in Python decodes the image, crops the central $2048\times2048$ pixels, subtracts the black level estimated from a dark corner of the image, and writes the result to shared memory as the measurement.
Note that the live capture uses JPEG images, whereas the PSF is calibrated from a RAW image.

\paragraph{Reconstruction}
A separate process performs Wiener filtering and NSDD inference on the GPU with PyTorch.
For Wiener filtering, the measurement and the PSF are zero-padded to $4096\times4096$ pixels, and we used $\lambda=7\times10^{-7}$ in the experiments in Sect.~\ref{sec:experiments}.
The central region of the Wiener reconstruction ($512\times512$ pixels by default) is resized to $256\times256$ pixels and passed to the network, whose output residual is added to its input.
We used the pretrained weights of Ref.~\cite{SilvaNeto2026NSDD} without retraining or fine-tuning.
The model was trained on Lensless-FFHQ, a dataset of lensless measurements of face images from FFHQ~\cite{Karras2019StyleGAN} displayed on a screen.
This dataset was captured with a machine-vision camera (Teledyne FLIR BFS-U3-28S5C; pixel pitch of 4.5~$\mu$m) and a radial amplitude mask~\cite{SilvaNeto2025SelfSupervised}; both the sensor and the coded mask thus differ from ours.

\paragraph{Display}
As shown in Fig.~\ref{fig:overview}(b), a graphical user interface (GUI) in a web browser shows the measurement and the reconstruction side by side.
It requests the next image 0.05~s after the previous request is completed.
The operator can switch the displayed reconstruction between the Wiener and NSDD outputs and change the PSF, the crop size, and the parameters of the Wiener filter.
Appendix~\ref{app:details} gives further details of the implementation and the operating procedure.

\section{Experiments}
\label{sec:experiments}

\subsection{Update rate and latency}
\label{sec:latency}

After an initial warm-up period, we ran three 30~s trials of live operation with video recording disabled, in which the camera captured JPEG images at ISO~40 with an exposure time of $1/100$~s and NSDD was applied to the central $512\times512$ pixels.
The update rate, which is defined as the number of new reconstructed images produced per second, was $1.765\pm0.002$ frames per second (mean and sample standard deviation over the three trials).

\begin{table}[!t]
  \caption{Measured processing time (mean and sample standard deviation over 159 frames). The upper six rows are separately measured intervals and do not cover the whole elapsed time in the lower two rows.}
  \label{tab:latency}
  \centering\small
  \begin{tabular}{@{}Lr@{}}
    \toprule
    Measured interval & Time [ms] \\
    \midrule
    Capture and JPEG transfer & $343.67 \pm 7.23$ \\
    JPEG decoding and preprocessing & $100.16 \pm 1.98$ \\
    Wiener filtering (GPU) & $37.94 \pm 0.61$ \\
    NSDD inference (GPU) & $34.75 \pm 4.56$ \\
    Postprocessing of the output & $37.68 \pm 1.10$ \\
    Preparation of the response & $111.68 \pm 1.78$ \\
    \midrule
    Capture request to reconstruction available in shared memory & $578.94 \pm 9.37$ \\
    Capture request to completion of the response & $738.52 \pm 10.81$ \\
    \bottomrule
  \end{tabular}
\end{table}

Table~\ref{tab:latency} lists the time spent in each stage, where the processing time on the GPU was measured with synchronization of the CUDA operations.
The reconstruction became available in shared memory 579~ms after the capture request, and the server finished preparing the first response containing that reconstruction after 739~ms.
The latter interval ends at the server and does not include rendering in the browser.

The reconstruction accounts for a small part of the update interval: Wiener filtering and NSDD inference took 73~ms in total on the GPU.
By contrast, capture and JPEG transfer took 344~ms, which was the longest stage, and JPEG decoding with preprocessing (100~ms) and preparation of the response (112~ms) also took longer than the reconstruction.
Online Resource 1, three frames of which are shown in Fig.~\ref{fig:overview}(c), is a video of the scene and the screen during live operation; it was recorded separately from these trials.

\subsection{Reconstructed images}
\label{sec:results}

\begin{figure}[!t]
  \centering
  \includegraphics[width=\linewidth]{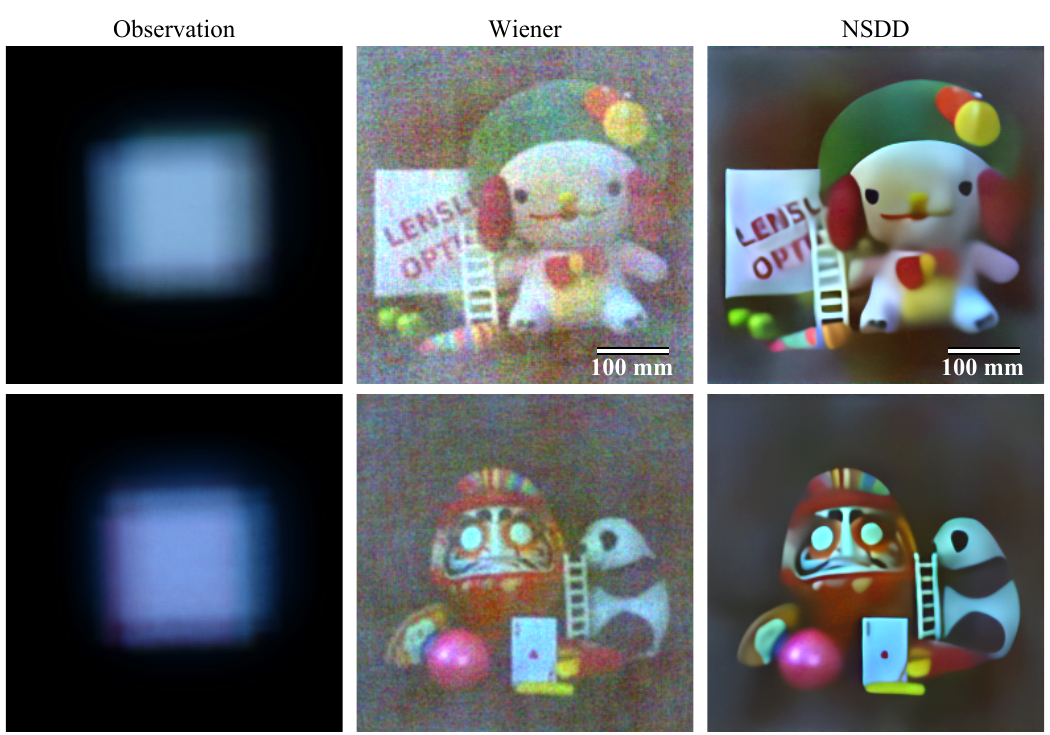}
  \caption{Results for two physical scenes captured under reflected light. Each row shows the observed coded image, the Wiener reconstruction, and the NSDD output obtained from the same exposure. The 100~mm scale bars are approximate.}
  \label{fig:results}
\end{figure}

Figure~\ref{fig:results} shows the results for two physical scenes captured under reflected light: a plush toy with a sign, which was illuminated by an LED lamp and placed approximately 500~mm from the camera as shown in Fig.~\ref{fig:optical-setup}(a), and a separate arrangement of figurines and colored objects.
Both scenes were captured and reconstructed with the same camera settings, PSF, reconstruction parameters, and network weights, and the two reconstructions show the same central field.
For display, the pixel values of the reconstructions in Fig.~\ref{fig:results} were multiplied by 1.5 and clipped; the quantitative analysis in Sect.~\ref{sec:resolution} used unadjusted values.
Although the coded images bear no resemblance to the scenes, the Wiener reconstructions recover the shapes and colors of the objects, including the letters on the sign, with noise-like artifacts that are noticeable in the dark background.
In the NSDD outputs, these artifacts are suppressed and the outlines of the objects are clearer.

These results answer the question raised in Sect.~\ref{sec:reconstruction} for the tested scenes.
Reference~\cite{SilvaNeto2026NSDD} reported that models trained on Lensless-FFHQ could reconstruct physical objects when the original capture system was used.
Our results show that the model that receives only the Wiener reconstruction also works for physical objects other than faces with a different sensor and mask when the PSF in the Wiener stage is calibrated for them.
Note that this evaluation is qualitative and is limited to a single combination of a camera and a mask.

\begin{figure}[!t]
  \centering
  \includegraphics[width=\linewidth]{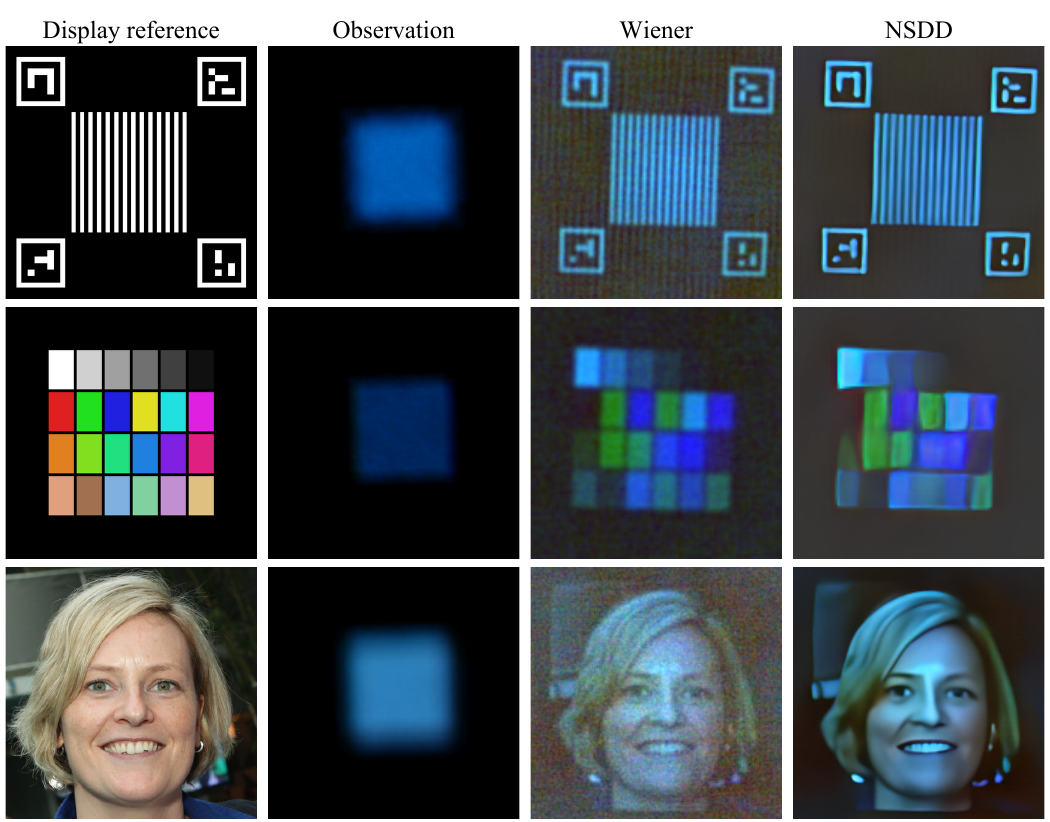}
  \caption{Results for targets displayed on a screen: a resolution chart, color patches, and a face photograph (image 00018 of FFHQ). The references are the displayed source images. Face photograph by Canadian Film Centre, \emph{CFC 25th Anniversary Celebration in LA} (CC BY 2.0, \ffhqPhotoLicense), from FFHQ~\cite{Karras2019StyleGAN}.}
  \label{fig:opticalexamples}
\end{figure}

Figure~\ref{fig:opticalexamples} shows the results for known targets displayed on a screen: a resolution chart, color patches, and a face photograph from FFHQ~\cite{Karras2019StyleGAN}, which was selected by visual inspection from the captured face photographs.
Both reconstructions reproduce the stripes and the surrounding markers of the chart.
For the color patches, to which no color calibration was applied, the boundaries are distorted and the colors are shifted; the color reproduction of the current system is therefore limited.
For the face photograph, the outline of the face, the eyes, and the mouth are easier to recognize in the NSDD output than in the Wiener reconstruction, whereas fine details are smoothed and a blue cast appears.
These comparisons are based on visual inspection.

\subsection{Angular resolution and field of view}
\label{sec:resolution}

We measured the angular resolution by using stripe charts displayed on a screen placed approximately 490~mm from the camera on the optical axis (Appendix~\ref{app:chart}).
A stripe period was regarded as resolved when the correspondence between the reconstructed and displayed stripes was verified and the mean contrast was at least 0.20.
The finest tested period that satisfied this criterion was approximately 61~arcmin per line pair for both the Wiener and NSDD reconstructions and for both the vertical and horizontal stripes.

The two reconstructions behaved differently around this limit.
For the resolved periods, the NSDD output had higher contrast; for example, 0.71 compared with 0.47 for the vertical stripes with a period of 140~arcmin per line pair.
At the next finer period of approximately 52~arcmin per line pair, as shown in Fig.~\ref{fig:chart-limit}, the stripes were still distinguishable in the Wiener reconstruction, although its contrast of 0.17--0.18 was below the criterion, whereas they became indistinct after the NSDD refinement.
Thus, NSDD improves the visibility of the structures resolved by Wiener filtering; however, it did not make a finer period resolvable.
Structures near the limit are better inspected in the Wiener output, for which the switching function of the GUI is useful.

We evaluated the horizontal field of view by rotating the camera in steps of $5^\circ$ while capturing a patch of vertical stripes (Appendix~\ref{app:chart}).
An angle was regarded as within the field of view when the correspondence of the stripes was verified over the whole patch in all three captures and the mean contrast was at least 50\% of its on-axis value.
In the Wiener reconstruction of the full $2048\times2048$ pixels, this criterion was satisfied at all the tested angles from $-20^\circ$ to $+20^\circ$, where the patch retained at least 86\% of its on-axis contrast, and was not satisfied at $\pm25^\circ$.
The horizontal field of view verified in this evaluation was thus $40^\circ$.
The default NSDD display, which uses the central $512\times512$ pixels of the Wiener reconstruction, showed the whole patch over a horizontal range of approximately $33^\circ$; this narrower range results from the crop and the size of the patch, not from the NSDD processing.

\section{Limitations}
\label{sec:limitations}

\paragraph{Update rate}
The update rate of 1.8 frames per second is suitable for static or slowly moving subjects, and fast motion is not followed smoothly (Online Resource 1).
The longest stage is the capture and transfer of still images, which took nearly five times as long as Wiener filtering and NSDD inference combined; a faster acquisition path is therefore the first step toward a higher update rate.
In addition, the GUI requests the measurement and the reconstruction independently; hence, the two images shown side by side do not necessarily originate from the same exposure.

\paragraph{Learned refinement}
NSDD is based on a generative prior learned from face images, and it can smooth fine details, shift colors, and merge structures near the resolution limit (Sects.~\ref{sec:results} and \ref{sec:resolution}).
The NSDD output should therefore be regarded as an image enhanced for visibility, and the Wiener output should be used when the fidelity of fine structures matters.

\paragraph{Calibration and imaging conditions}
The PSF was calibrated at a distance of 450~mm, whereas the plush toy scene and the stripe charts were approximately 500~mm and 490~mm from the camera, respectively.
A substantial change in the object distance causes a mismatch with the calibrated PSF and may require recalibration; the tolerable range of distances was not evaluated.
External illumination can also disturb lensless measurements~\cite{Bezzam2025ExternalIllumination}, and the performance under ambient-light conditions other than that in Fig.~\ref{fig:optical-setup}(a) was not evaluated.
The field of view was evaluated only in the horizontal direction.

\section{Conclusion}
\label{sec:conclusion}

We reported Lensless Live, a live lensless imaging system built by attaching a coded amplitude mask to the lens mount of an unmodified off-the-shelf camera, in which each frame is reconstructed by Wiener filtering with a calibrated PSF followed by a single forward pass of a pretrained NSDD model.
The system implemented on a Sony $\alpha$7S~III produced 1.8 new reconstructions per second; the mean time from a capture request to the readiness of the server response was 0.74~s, of which Wiener filtering and NSDD inference took only 73~ms.
The finest resolved stripe period was approximately 61~arcmin per line pair, and a horizontal field of view of $40^\circ$ was verified in the Wiener reconstruction.
NSDD made the resolved structures easier to see; however, it did not make finer stripes resolvable.
The operator can therefore view the scene with the NSDD output and switch to the Wiener output to inspect fine patterns.
The NSDD model could be reused in our system without retraining, although its training data had been captured with a different sensor and mask.

The system shows that a lensless camera operating live can be built from an off-the-shelf camera, a coded mask, and a computer, and we hope that the configuration and performance documented here will serve as a reference for those who build and test such cameras.
Future work includes a faster acquisition path, a quantitative evaluation of the reuse of the learned refinement across masks and cameras, and an evaluation under ambient light.

\begin{acknowledgements}
This work was supported by JST FOREST (JPMJFR206K). The authors thank the Nanofabrication Shop at SANKEN, The University of Osaka, for support.
A large language model (Claude, Anthropic) was used to assist in writing the text and in composing Figs.~1--3. The authors reviewed and edited all the content and take full responsibility for it.
\end{acknowledgements}

\section*{Conflict of interest}
The authors declare that they have no conflict of interest.

\section*{Data availability}
The source code of the system will be made publicly available at \href{https://github.com/TN-CIG/LenslessLive}{\nolinkurl{https://github.com/TN-CIG/LenslessLive}} upon publication.
The repository documents the Windows setup, including SDK acquisition, USB-driver installation, camera-bridge compilation, and frontend installation.
It also provides a link to the pretrained NSDD weights distributed by the NSDD authors.

\section*{Supplementary information}
Online Resource 1 is a video of the system in live operation (MP4, 14~s, without sound). The GUI in the video indicates $\lambda=3\times10^{-6}$; the timing results in Table~\ref{tab:latency} were obtained in separate trials. The reconstructions in Fig.~\ref{fig:overview}(c) were cropped from the screen in the video frames and geometrically rectified.

\appendix
\section{Details of the implementation and operation}
\label{app:details}

\subsection{PSF calibration}
\label{app:psf}

We capture an exposure bracket of uncompressed RAW images at ISO~40, which is an extended low setting of the camera, with the SDK.
The exposure time is varied from 1/8000~s to 1~s in steps of approximately a factor of two, and we select the longest exposure in which every pixel of the raw mosaic stays below 98\% of the range between the black and white levels (1/15~s for the mask used here).
The selected image is demosaiced with unit white balance and linear gamma.
The central $2048\times2048$ pixels are then cropped, the black level is subtracted, the PSF is restricted to the rectangular support of the mask shadow, and each color channel is normalized to unit sum.
The calibrated PSF is registered in a configuration file so that it can be selected during operation.

\subsection{Software}
\label{app:software}

\begin{figure}[!t]
  \centering
  \input{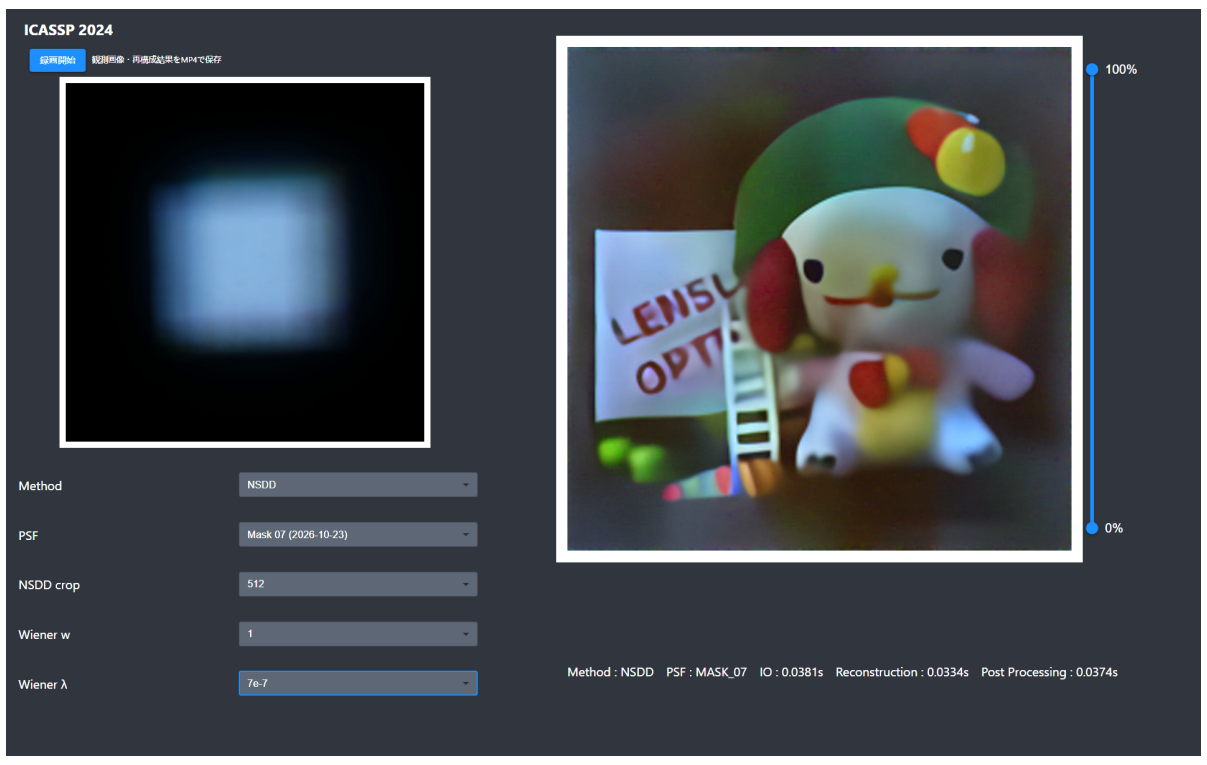}
  \caption{GUI during live operation. The left and right views show the measurement and the NSDD reconstruction, respectively.}
  \label{fig:gui}
\end{figure}

In the Wiener filtering, the spatial origin of the padded arrays is shifted to the first element before the Fourier transforms and is shifted back to the center after the inverse transform, and the central $2048\times2048$ pixels of the result are retained as the Wiener reconstruction.
The implementation also has a weight $w$ that multiplies the PSF in the filter and can be changed in the GUI together with $\lambda$; Eq.~(\ref{eq:wiener}) corresponds to $w=1$, which was used in the experiments.
In NSDD~\cite{SilvaNeto2026NSDD}, a student network is trained to output a residual so that its sum with the Wiener reconstruction, which approximates $A^{\dagger}y$, reproduces the image reconstructed by a teacher based on DDNM+, an extension of DDNM that accounts for measurement noise.
The residual is added without an explicit null-space projection; hence, it can also correct the range-space component.
The network consists of an input U-Net followed by a guided-diffusion U-Net that is evaluated once at a fixed diffusion timestep of $t=59$, and the crop size of its input is selectable from 256 to 768 pixels per side.
We used the weights of the variant that receives only the Wiener reconstruction (\texttt{model\_NSDD\_ablation\_Ay.pth}), whose teacher uses a diffusion model pretrained on FFHQ.
The backend and the GUI, which is shown in Fig.~\ref{fig:gui}, are implemented with FastAPI and React, respectively, and the two image streams can be recorded as a video.

\subsection{Operation}
\label{app:operation}

The mask holder is attached to the lens mount, and the camera setting that permits shutter release without a lens (``Release w/o Lens'' on the camera used here) is enabled.
The camera is connected to the computer via USB, the processes are started, and the PSF of the installed mask is selected in the GUI.
The Wiener output is inspected before the learned refinement is enabled, because problems in the calibration or the exposure appear directly at this stage.
The exposure time and the ISO setting are chosen so that the coded image is not saturated; the display-range control of the GUI changes only the rendering.
For a moving subject, the exposure time determines the motion blur, whereas the time for transfer and reconstruction determines how quickly the display responds.
When the position of the mask, the distance between the mask and the sensor, or the preprocessing of the images changes, the PSF must be calibrated again.
It is useful to record the exposure time, the ISO setting, the selected PSF, the parameters of the Wiener filter, and the crop size for each demonstration.

\begin{table}[!t]
  \caption{Angular period and mean contrast over three captures for each stripe condition. V and H denote vertical and horizontal stripes, respectively. Bold values satisfy the criterion. A dash indicates that the correspondence of the stripes could not be verified.}
  \label{tab:chart-periods}
  \centering\small
  \setlength{\tabcolsep}{3pt}
  \begin{tabular}{@{}rrrrrrr@{}}
    \toprule
    Period [px] & \multicolumn{2}{c}{[arcmin/lp]} & \multicolumn{2}{c}{Contrast (V)} & \multicolumn{2}{c}{Contrast (H)} \\
     & V & H & Wiener & NSDD & Wiener & NSDD \\
    \midrule
    128 & 140.3 & 139.3 & \textbf{0.469} & \textbf{0.707} & \textbf{0.486} & \textbf{0.551} \\
    96 & 105.2 & 104.4 & \textbf{0.476} & \textbf{0.735} & \textbf{0.485} & \textbf{0.656} \\
    64 & 70.2 & 69.6 & \textbf{0.354} & \textbf{0.603} & \textbf{0.358} & \textbf{0.637} \\
    56 & 61.4 & 60.9 & \textbf{0.280} & \textbf{0.363} & \textbf{0.269} & \textbf{0.481} \\
    48 & 52.6 & 52.2 & 0.171 & -- & 0.184 & 0.156 \\
    32 & 35.1 & 34.8 & -- & -- & -- & -- \\
    24 & 26.3 & 26.1 & -- & -- & -- & -- \\
    \bottomrule
  \end{tabular}
\end{table}

\begin{figure}[!t]
  \centering
  \includegraphics[width=0.9\linewidth]{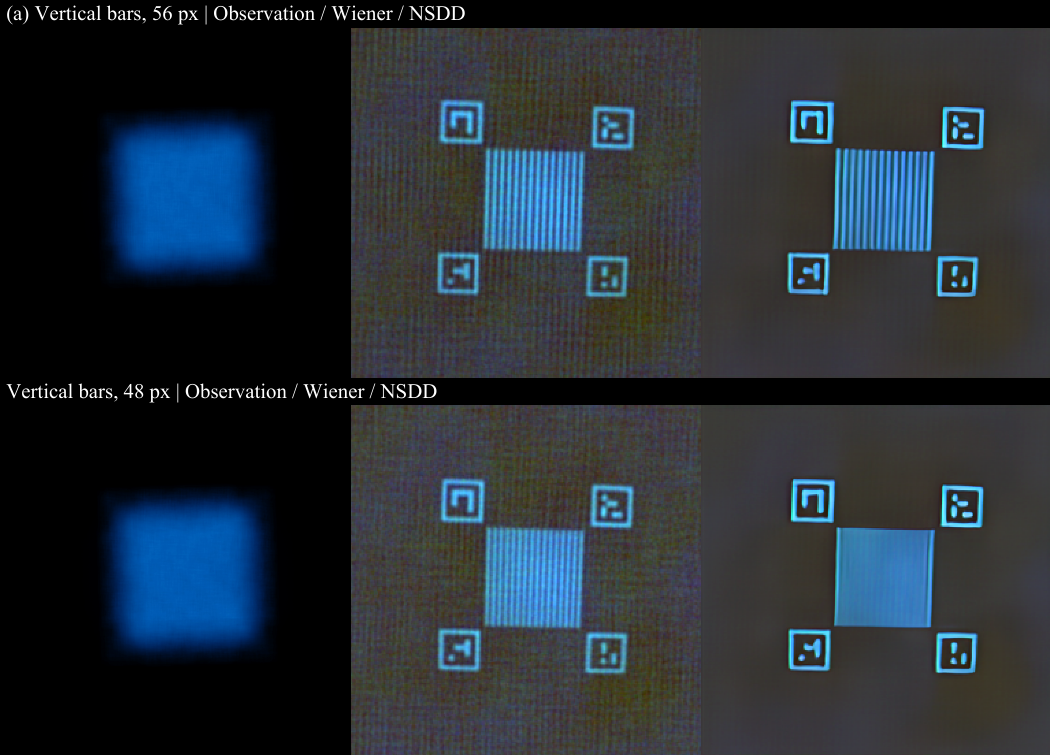}\par\smallskip
  \includegraphics[width=0.9\linewidth]{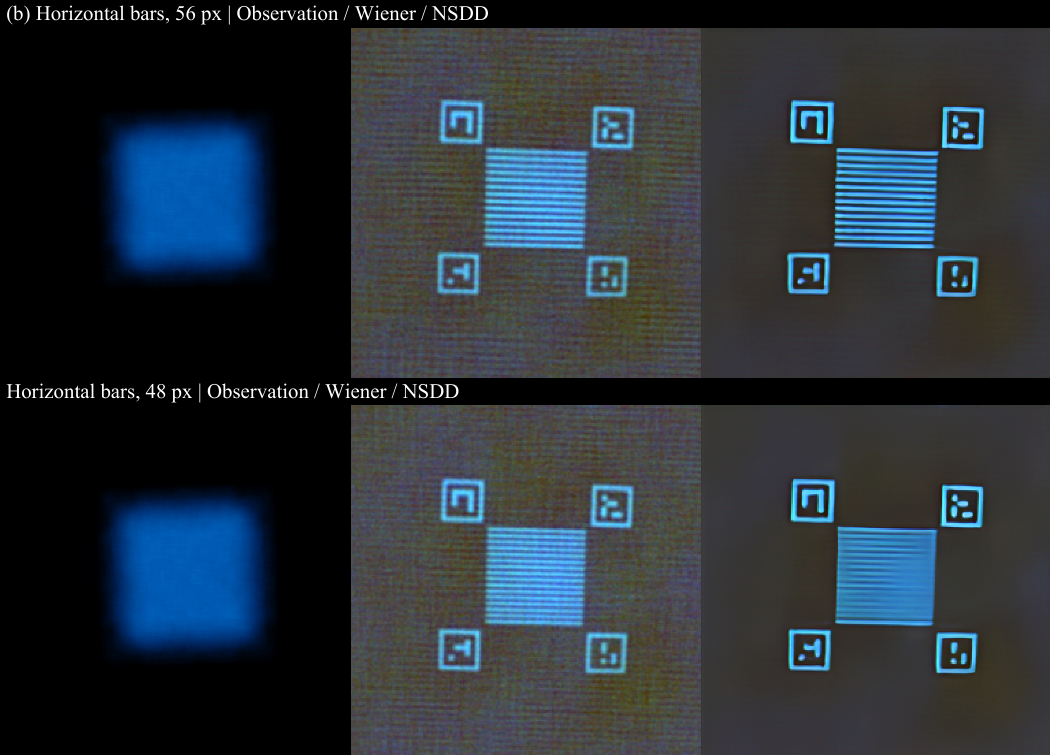}
  \caption{Reconstructions near the resolution limit for (a) vertical and (b) horizontal stripes with periods of 56 (top) and 48 (bottom) display pixels. The columns show the observed coded image, the Wiener reconstruction, and the NSDD output.}
  \label{fig:chart-limit}
\end{figure}

\begin{table}[!t]
  \caption{Mean contrast relative to the on-axis contrast at each horizontal angle. Each column is normalized by its own on-axis value. A dash indicates that the whole patch was not contained in the cropped field.}
  \label{tab:chart-fov}
  \centering\small
  \begin{tabular}{rrr}
    \toprule
    Angle [deg] & Full Wiener & NSDD, default crop \\
    \midrule
    $-20$ & 0.965 & -- \\
    $-15$ & 0.946 & 0.946 \\
    $-10$ & 1.016 & 0.983 \\
    $-5$ & 0.996 & 1.025 \\
    $0$ & 1.000 & 1.000 \\
    $+5$ & 1.019 & 0.955 \\
    $+10$ & 1.023 & 0.945 \\
    $+15$ & 0.948 & 0.890 \\
    $+20$ & 0.863 & -- \\
    \bottomrule
  \end{tabular}
\end{table}

\begin{figure}[!t]
  \centering
  \includegraphics[width=0.9\linewidth]{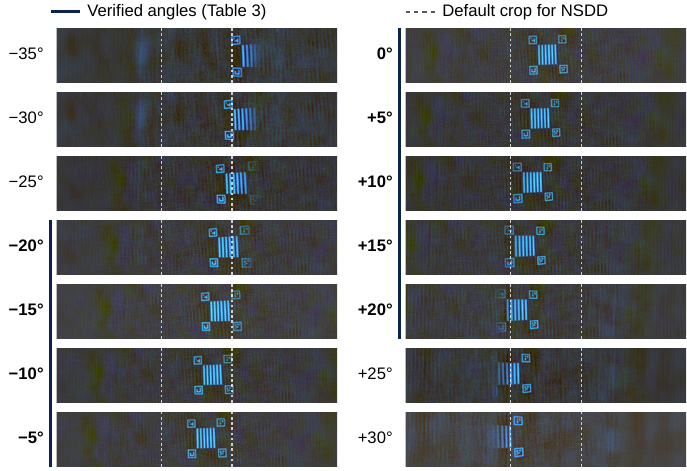}
  \caption{Wiener reconstructions in the horizontal sweep. For each angle, a horizontal band containing the target is shown over the full width of the reconstruction. The bars mark the angles that satisfied the criterion, and the dashed lines indicate the default crop for NSDD.}
  \label{fig:fov-sweep}
\end{figure}

\section{Measurement with stripe charts}
\label{app:chart}

\subsection{Angular resolution on the optical axis}
\label{app:resolution}

Stripes were displayed on a black background on a screen of approximately 600~mm $\times$ 335~mm driven by a 4K signal ($3840\times2160$ pixels) and were captured on the optical axis at a distance of approximately 490~mm.
We tested seven stripe periods for each of the vertical and horizontal orientations with three JPEG images per condition (42 captures in total).
The stripe patch was a square of 784 display pixels per side for the period of 56 display pixels, so that it contained an integer number of line pairs, and 768 display pixels per side for the other periods.
The contrast was defined as $C=(L_\mathrm{W}-L_\mathrm{B})/(L_\mathrm{W}+L_\mathrm{B})$, where $L_\mathrm{W}$ and $L_\mathrm{B}$ are the mean levels of the bright and dark bars, respectively, and the Wiener and NSDD reconstructions were compared in the same central field.
A period was regarded as resolved when the correspondence between the reconstructed and displayed stripes was verified and the mean contrast over the three captures was at least 0.20; this threshold and that of 50\% in Appendix~\ref{app:fov} are operational criteria adopted in this paper.
The angular period of a line pair with a period $p$ at a distance $D$ is $2\arctan(p/(2D))$.

Table~\ref{tab:chart-periods} lists the results, and Fig.~\ref{fig:chart-limit} shows the reconstructions for the periods of 56 and 48 display pixels.
At 48 display pixels (approximately 52~arcmin per line pair), the mean contrast of the Wiener reconstruction was 0.171 for the vertical stripes and 0.184 for the horizontal stripes, which are below the criterion, and the stripes nearly merged after the NSDD refinement in the example of the vertical stripes.

\subsection{Horizontal field of view}
\label{app:fov}

The camera was rotated horizontally in steps of $5^\circ$, and a patch of vertical stripes with a period of 128 display pixels (approximately 20~mm, or 140~arcmin per line pair) was captured three times at each angle.
The field of view was evaluated on the Wiener reconstruction of the full $2048\times2048$ pixels before the central crop.
An angle was regarded as within the field of view when the correspondence of the stripes was verified over the whole patch in all three captures and the mean contrast was at least 50\% of its on-axis value, which was 0.469.

Table~\ref{tab:chart-fov} lists the results, and Fig.~\ref{fig:fov-sweep} shows the Wiener reconstructions at all the tested angles.
The criterion was satisfied at all the angles from $-20^\circ$ to $+20^\circ$, where the contrast relative to the on-axis value was 0.965 at $-20^\circ$ and 0.863 at $+20^\circ$.
At $-25^\circ$ and $+25^\circ$, the correspondence could not be verified over the whole patch in all three captures; hence, the criterion was not satisfied, and the horizontal field of view verified in this evaluation was $40^\circ$.
With the default crop of $512\times512$ pixels used for NSDD, all the stripes were visible from $-15^\circ$ to $+15^\circ$ on the $5^\circ$ grid, and finer measurements near the boundaries showed that the whole patch was displayed over a horizontal range between $32^\circ$ and $34^\circ$ wide, which depends on the size of the patch and the crop size.

\bibliographystyle{spphys}
\bibliography{references}

\begin{thebibliography}{10}
\providecommand{\url}[1]{{#1}}
\providecommand{\urlprefix}{URL }
\expandafter\ifx\csname urlstyle\endcsname\relax
  \providecommand{\doi}[1]{DOI \discretionary{}{}{}#1}\else
  \providecommand{\doi}{DOI \discretionary{}{}{}\begingroup
  \urlstyle{rm}\Url}\fi

\bibitem{Boominathan2022Optica}
V.~Boominathan, J.T. Robinson, L.~Waller, A.~Veeraraghavan, Optica
  \textbf{9}(1), 1 (2022)

\bibitem{Asif2017FlatCam}
M.S. Asif, A.~Ayremlou, A.~Sankaranarayanan, A.~Veeraraghavan, R.G. Baraniuk,
  IEEE Transactions on Computational Imaging \textbf{3}(3), 384 (2017)

\bibitem{Antipa2018DiffuserCam}
N.~Antipa, G.~Kuo, R.~Heckel, B.~Mildenhall, E.~Bostan, R.~Ng, L.~Waller,
  Optica \textbf{5}(1), 1 (2018)

\bibitem{Monakhova2019Learned}
K.~Monakhova, J.~Yurtsever, G.~Kuo, N.~Antipa, K.~Yanny, L.~Waller, Optics
  Express \textbf{27}(20), 28075 (2019)

\bibitem{Khan2022FlatNet}
S.S. Khan, V.~Sundar, V.~Boominathan, A.~Veeraraghavan, K.~Mitra, IEEE
  Transactions on Pattern Analysis and Machine Intelligence \textbf{44}(4),
  1934 (2022)

\bibitem{SilvaNeto2025SelfSupervised}
J.R.C.S.A.V. Silva~Neto, H.~Kawachi, Y.~Yagi, T.~Nakamura, Optical Review
  \textbf{32}(4), 664 (2025).
\newblock \doi{10.1007/s10043-025-00992-x}

\bibitem{Shimano2018FresnelLensless}
T.~Shimano, Y.~Nakamura, K.~Tajima, M.~Sao, T.~Hoshizawa, Applied Optics
  \textbf{57}(11), 2841 (2018).
\newblock \doi{10.1364/AO.57.002841}

\bibitem{Nakamura2020FZAColorSynthesis}
T.~Nakamura, T.~Watanabe, S.~Igarashi, X.~Chen, K.~Tajima, K.~Yamaguchi,
  T.~Shimano, M.~Yamaguchi, Optics Express \textbf{28}(26), 39137 (2020).
\newblock \doi{10.1364/OE.410210}

\bibitem{Zhang2025ProgrammableFZA}
X.~Zhang, B.~Wang, S.~Li, K.~Liang, H.~Guan, Q.~Chen, C.~Zuo, Science Advances
  \textbf{11}(12), eadt3909 (2025).
\newblock \doi{10.1126/sciadv.adt3909}

\bibitem{Kawachi2024LenslessDemo}
H.~Kawachi, T.~Nakamura, J.R.C.S.A.V. Silva~Neto, Y.~Makihara, Y.~Yagi.
\newblock Revolutionizing photography: Demonstration of lensless imaging by
  replacing the lenses with a thin radial coded mask in consumer-grade cameras.
\newblock IEEE ICASSP 2024 Show and Tell Demos, DEMO-2A.1, Seoul, Korea (2024).
\newblock \url{https://cmsworkshops.com/ICASSP2024/view_demosession.php?mid=51}

\bibitem{Bezzam2023LenslessPiCam}
E.~Bezzam, S.~Kashani, M.~Vetterli, M.~Simeoni, Journal of Open Source Software
  \textbf{8}(86), 4747 (2023)

\bibitem{SilvaNeto2026NSDD}
J.R.C.S.A.V. Silva~Neto, H.~Kawachi, Y.~Yagi, T.~Nakamura, in \emph{2026 IEEE
  International Conference on Computational Photography (ICCP)} (2026), pp.
  1--11.
\newblock \doi{10.1109/ICCP69532.2026.11668888}

\bibitem{Goodman1996FourierOptics}
J.W. Goodman, \emph{Introduction to {Fourier} Optics}, 2nd edn. (McGraw-Hill,
  New York, 1996)

\bibitem{Wang2023DDNM}
Y.~Wang, J.~Yu, J.~Zhang, in \emph{International Conference on Learning
  Representations (ICLR)} (2023)

\bibitem{Cai2024PhoCoLens}
X.~Cai, Z.~You, H.~Zhang, W.~Liu, J.~Gu, T.~Xue, in \emph{Advances in Neural
  Information Processing Systems (NeurIPS)} (2024)

\bibitem{Karras2019StyleGAN}
T.~Karras, S.~Laine, T.~Aila, in \emph{Proceedings of the IEEE/CVF Conference
  on Computer Vision and Pattern Recognition (CVPR)} (2019), pp. 4401--4410

\bibitem{Bezzam2025ExternalIllumination}
E.~Bezzam, S.~Peters, M.~Vetterli, in \emph{2025 IEEE International Conference
  on Acoustics, Speech and Signal Processing (ICASSP)} (2025).
\newblock \doi{10.1109/ICASSP49660.2025.10888030}

\end{thebibliography}

\end{document}